\pdfoutput=1
\documentclass[letterpaper, 10 pt, journal, twoside]{IEEEtran}

\usepackage{xcolor}
\usepackage{amsmath}
\usepackage{amssymb}
\usepackage{booktabs}
\usepackage{tabularx}
\usepackage{multirow}
\usepackage{threeparttable}
\usepackage{graphicx}
\usepackage{pifont}
\usepackage{colortbl}
\usepackage{centernot}
\usepackage{url}
\usepackage{cite}

\title{\textbf{Hi-SCoPE}: \textbf{Hi}erarchical \textbf{S}urgical Action \textbf{C}anonicalization f\textbf{o}r \textbf{P}olicy Learning in the \textbf{E}ndoscopic Camera Frame}

\author{Lidian Wang, Sha Zhang$^{*}$, Yu Sheng, Yifan Duan, Wenxi Liang, Xuesheng Wang, Min Cheng, Jianmin Ji, and Yanyong Zhang, \IEEEmembership{Fellow, IEEE}%
\thanks{Lidian Wang, Yu Sheng, Wenxi Liang, Jianmin Ji, and Yanyong Zhang are with the University of Science and Technology of China, Hefei 230026, China (e-mail: {\tt\footnotesize \{lidianw, shengyu724, wenxi\}@mail.ustc.edu.cn}; {\tt\footnotesize \{jianmin, yanyongz\}@ustc.edu.cn}).}%
\thanks{Sha Zhang is with The Chinese University of Hong Kong, Hong Kong, China (e-mail: {\tt\footnotesize zhangsha2048@gmail.com}).}%
\thanks{Yifan Duan is with LYNSENSE, Shanghai 200030, China (e-mail: {\tt\footnotesize duanyifan@lynsense.net}).}%
\thanks{Xuesheng Wang and Min Cheng are with Tuodao Medical Technology Company, Ltd., Nanjing 210012, China (e-mail: {\tt\footnotesize \{wangxuesheng, chengmin\}@tuodaomed.com}).}%
\thanks{$^{*}$Corresponding author.}%
}

\begin{document}
\bstctlcite{IEEEexample:BSTcontrol}

\maketitle
\thispagestyle{empty}

\begin{abstract}
Endoscope-only policy training and deployment across surgical robot setups require a consistent absolute action representation in the endoscopic camera frame.
However, even after existing methods map recorded poses into this frame, kinematic errors and actuation nonidealities can leave the mapped poses inconsistent with visual observations.
Global alignment between poses and visual observations can reduce systematic offsets but cannot capture all local deviations, whereas per-frame refinement can fit local errors but may amplify visual noise without a shared global reference.
We therefore seek to combine global alignment and local refinement while preserving coherent local motion to construct visually aligned camera-frame action trajectories for policy training, a task we call action canonicalization.
We propose Hi-SCoPE, a two-stage hierarchical framework.
Stage~1 performs global alignment by estimating a rigid transform for each recorded trajectory via differentiable rendering, supervised by instrument masks.
With this transform fixed, Stage~2 refines the remaining per-frame discrepancies under geometric and motion constraints.
This pipeline yields visually aligned absolute action labels, enabling policy training on demonstrations aggregated across source setups.
At deployment, for each arm in a target setup, two-stage calibration and offline Gaussian process regression (GPR) provide a global mapping and pose-dependent compensation that together convert predictions from a policy shared across setups into executable commands.
We evaluate trajectory alignment and policy performance on peg transfer, needle pickup, and knot tying using two source setups and three held-out target setups.
Hi-SCoPE achieves a mean reprojection error of 9.97 pixels, a 28.8\% reduction relative to the strongest adapted alignment baseline, and an overall real-robot success rate of 83.6\%, 15.6 percentage points higher than the strongest baseline configuration.
\end{abstract}


\section{INTRODUCTION}

\IEEEPARstart{R}{ecent} imitation-learning systems for surgical robots have demonstrated promising performance on fine-grained manipulation tasks~\cite{Samuel2025Willyour,kim2024surgicalrobottransformersrt,kim2025srthhierarchicalframeworkautonomous}.
Surgical Robot Transformer (SRT)~\cite{kim2024surgicalrobottransformersrt}, a representative example, achieves robust manipulation by combining endoscopic and wrist-camera observations with hybrid-relative (H-R) action representations. 
However, its ablation shows that removing wrist-camera observations substantially degrades the performance of policies using H-R actions.
This degradation may arise because relative pose increments are less directly anchored to the intended target without local wrist-view feedback, consistent with prior findings that absolute end-effector targets can be more stable than step-wise deltas for long-range reaching~\cite{sundaresan2025homerlearninginthewildmobile}.
Since the deployment of wrist cameras is constrained by workspace, sterilization, and instrument-integration requirements in surgical environments, we investigate absolute actions that explicitly specify desired tool poses for an endoscope-only policy.

\begin{figure}[t]
\centering
\vspace{5pt}
\includegraphics[width=0.84\linewidth]{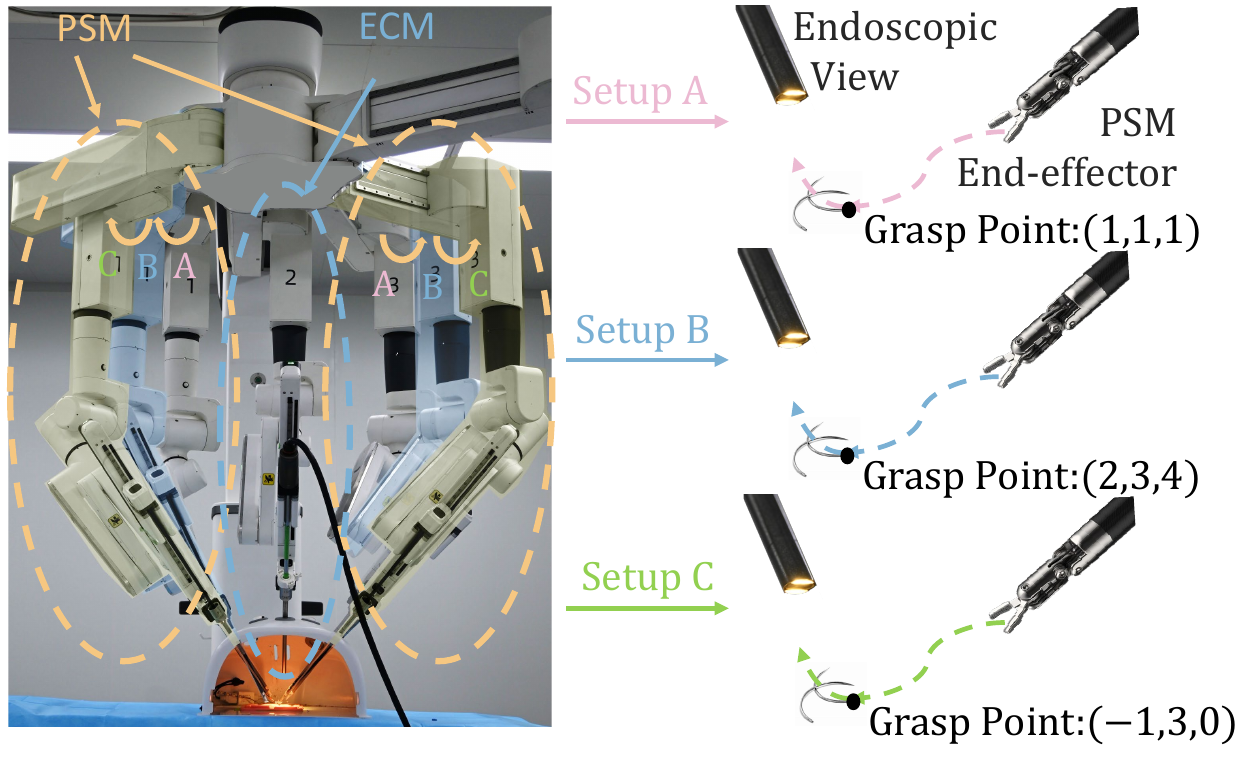}
\vspace{-1em}
\caption{\textbf{Mismatch between observation and action.} Visually similar states in the endoscopic view can be matched with inconsistent action labels under different setups, causing conflicting supervision for imitation learning. Different colors represent different setups.
}
\label{fig:first}
\vspace{-2em}
\end{figure}

However, directly training a policy on the absolute poses recorded in expert demonstrations can hinder cross-setup learning and deployment because the action labels are expressed in setup-dependent frames.
During demonstration collection, absolute poses are recorded in the patient-side manipulator (PSM) base frame. 
Different setups correspond to changes in the relative transformation between this base frame and the endoscopic camera.
Consequently, the same desired tool pose relative to the endoscopic view can correspond to different PSM-base-frame action values across setups, as illustrated in Fig.~\ref{fig:first}.
When such demonstrations are aggregated, similar endoscopic observations can be paired with different action targets, even though the underlying PSM base configuration may not be visible.
Multi-setup policy learning therefore calls for an action reference frame that provides more consistent supervision across setups and supports transfer to unseen setups.
We use absolute poses expressed in the endoscopic camera frame to relate the action targets to the policy's visual observations.

Hand-eye calibration and visual instrument tracking provide routes to obtaining camera-frame poses.
SurgCalib~\cite{wu2026surgcalibgaussiansplattingbasedhandeye} estimates a global hand-eye transformation from the PSM base frame to the endoscopic camera frame through visually guided pose refinement. 
Instrument-Splatting~\cite{Yang2026InstrSplate} directly refines per-frame instrument poses in the camera frame.
However, camera-frame pose estimates can still deviate from observed instrument motion because of kinematic modeling errors and actuation nonidealities~\cite{Cui2022CaveatsOT,Richter2022RoboticToolTracking}.
The discrepancy can include a dominant global offset and local deviations that vary with instrument configuration and motion~\cite{Richter2022RoboticToolTracking,Hwang2020EfficientlyCC}.
A single global transform can reduce the dominant offset but cannot capture all local deviations.
Conversely, per-frame alignment can capture local pose deviations, but without a shared global reference it may overfit noisy or ambiguous visual evidence and produce inconsistent corrections across frames.
Remaining biases and unstable local corrections can associate similar visual conditions with inconsistent pose targets even after the coordinate frame is unified, degrading the quality of policy supervision.
Therefore, our goal is to combine global alignment with local refinement to construct camera-frame action trajectories that match endoscopic observations and preserve coherent local motion, providing consistent supervision for policy training.
We refer to this task as action canonicalization.

In this paper, we propose \textbf{Hi-SCoPE} (\textbf{Hi}erarchical \textbf{S}urgical Action \textbf{C}anonicalization f\textbf{o}r \textbf{P}olicy Learning in the \textbf{E}ndoscopic Camera Frame), a two-stage hierarchical framework for action canonicalization.
Stage~1 estimates a global transform for each recorded trajectory, using visual supervision across frames to align the raw kinematic poses with the endoscopic observations.
With this transform fixed, Stage~2 refines the remaining per-frame discrepancies that a single global mapping cannot capture.
This hierarchy combines a shared global reference with the flexibility to correct local deviations when constructing camera-frame action labels.
Geometric and motion constraints further limit the influence of observation noise on local corrections in Stage~2.
The resulting camera-frame trajectories provide action supervision for training an endoscope-only policy on aggregated demonstrations from multiple source setups.
At deployment, for each arm in a target setup, we apply both stages to a calibration trajectory and fit an offline Gaussian process regression (GPR) model to predict pose-dependent compensation~\cite{Mahler2014GPR}. 
Together with the global mapping, this compensation converts policy predictions into executable commands.
The policy remains fixed across setups, without requiring target task demonstrations for training.

We evaluate Hi-SCoPE on three real-robot surgical manipulation tasks adapted from Open-H-Embodiment~\cite{consortium2026openhembodimentlargescaledatasetenabling}: peg transfer, needle pickup, and knot tying.
Policies are trained on demonstrations collected from two source setups and evaluated on three held-out target setups with a fixed endoscopic viewpoint and varying PSM base poses.
Compared with Instrument-Splatting, the strongest adapted alignment baseline, Hi-SCoPE reduces reprojection error from 14.01 to 9.97 pixels.
The resulting policies achieve 83.6\% overall task success, exceeding the strongest baseline configuration by 15.6 percentage points.
These results support the value of canonical camera-frame supervision and deployment compensation for endoscope-only policy learning across the tested PSM configurations.

The main contributions of this work are as follows:
\begin{itemize}
    \item We formulate action canonicalization as the construction of visually aligned absolute camera-frame action trajectories that preserve coherent local motion, providing consistent supervision for multi-setup, endoscope-only imitation learning.

    \item We propose Hi-SCoPE, a hierarchical framework that combines global trajectory alignment with local pose refinement to construct camera-frame action supervision and supports target-setup execution through offline calibration and compensation.

    \item We validate Hi-SCoPE on three real-robot tasks across three held-out target setups, demonstrating improvements in trajectory alignment and task success.
\end{itemize}

\section{RELATED WORK}

\subsection{Surgical Imitation Learning and Action Representations}

Surgical imitation learning has demonstrated the promise of visuomotor control from expert demonstrations~\cite{Samuel2025Willyour}.
SRT~\cite{kim2024surgicalrobottransformersrt} addresses inaccurate kinematics with hybrid-relative actions and additional wrist-camera observations.
RCM-ACT~\cite{wang2026rcmactimitationlearningdynamic} uses predefined fiducials for episode-level kinematic realignment, establishing a common coordinate system for policy learning.
These approaches highlight the importance of action representation and coordinate consistency.
Hi-SCoPE constructs absolute camera-frame supervision by visually refining recorded trajectories, supporting endoscope-only policy learning from demonstrations aggregated across setups.

\subsection{Surgical Robot Calibration and Tool Localization}

Robot-camera calibration estimates frame mappings, while tool localization estimates instrument poses from visual observations.
Target-based calibration uses known markers or external tracking systems~\cite{Orhan2020CameraRobotCalibSurgical}.
Targetless approaches exploit instrument geometry and robot kinematics without a dedicated calibration object~\cite{pachtrachai2016hand}.
Feature-based localization uses detected keypoints or shaft features, whose reliability depends on visibility and detection accuracy~\cite{Lu_2022,Richter2022RoboticToolTracking}.
Dense mask alignment provides complementary evidence over visible instrument regions.
Hi-SCoPE extends visual alignment to policy supervision by correcting recorded trajectories within a common camera-frame action space.

\subsection{Differentiable Rendering for Surgical Instrument Alignment}

Differentiable rendering provides dense image-space supervision for instrument alignment.
Liang et al.~\cite{Liang2025DifferentialbeRenderingbased} match CAD meshes to observed silhouettes.
Instrument-Splatting~\cite{Yang2026InstrSplate} and Instrument-Splatting++~\cite{yang2026instrumentsplattingcontrollablesurgicalinstrument} use articulated Gaussian representations for pose tracking and digital-twin reconstruction, while SurgCalib~\cite{wu2026surgcalibgaussiansplattingbasedhandeye} combines Gaussian rendering with RCM-constrained pose refinement for hand-eye calibration.
Hi-SCoPE supports both Gaussian and mesh renderers as alignment tools within a hierarchical formulation.
It first estimates a global transform for each trajectory and then holds it fixed while refining local discrepancies, retaining both corrections in the camera-frame action labels.
This combines a shared global reference with local flexibility for policy supervision.
Target-setup calibration and compensation further connect the resulting action space to executable commands.

\begin{figure*}[t]
\centering
\includegraphics[width=0.95\textwidth]{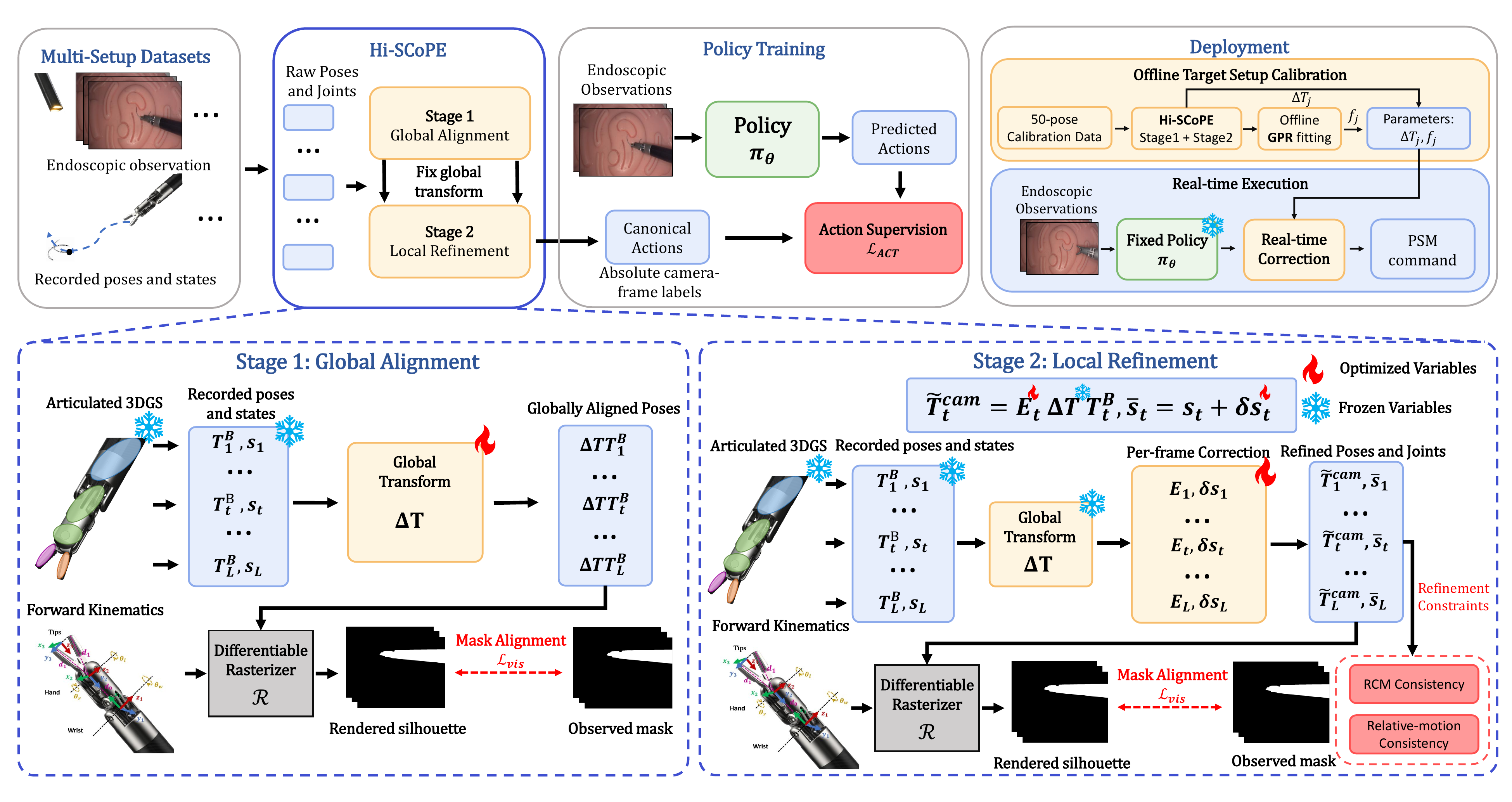}
\vspace{-2em}
\caption{\textbf{Overview of hierarchical action canonicalization for surgical imitation learning.}
\textbf{Top.}
Hi-SCoPE refines raw PSM trajectories into absolute camera-frame action targets for training an endoscope-only policy across setups.
For each target setup, two-stage calibration and a compensation model fitted offline convert predictions from the fixed policy into executable commands.
\textbf{Bottom.}
Hi-SCoPE processes a single recorded trajectory in two stages.
Stage~1 establishes a shared global alignment for the trajectory.
Stage~2 holds this transform fixed and refines local discrepancies under geometric and motion constraints.
A fixed articulated renderer provides visual supervision for both stages.
}
\label{fig:method_pipeline}
\vspace{-2em}
\end{figure*}

\section{METHOD}

\subsection{Overview}
\label{sec:method_overview}

Hi-SCoPE constructs absolute camera-frame action supervision from demonstrations recorded across robot-camera setups.
It first establishes a global alignment, then refines local discrepancies within this reference to align the recorded motion with endoscopic observations.
The refined trajectories provide policy supervision, while target-setup calibration and compensation connect the learned action space to executable commands.
Fig.~\ref{fig:method_pipeline} summarizes the framework.

Consider datasets \(\{\mathcal D_i\}_{i=1}^{N}\) collected under \(N\) robot-camera setups, where \(\mathcal D_i=\{\tau_{i,r}\}_{r=1}^{R_i}\) contains \(R_i\) demonstrations for setup \(i\).
The \(r\)-th demonstration is \(\tau_{i,r}=\{(o_{i,r,t},T^{B_i}_{i,r,t},s_{i,r,t},g_{i,r,t})\}_{t=1}^{L_{i,r}}\), with \(L_{i,r}\) frames.
At frame \(t\), \(o_{i,r,t}\) denotes the endoscopic observation, \(T^{B_i}_{i,r,t}\in SE(3)\) denotes the raw PSM pose expressed in the PSM base frame \(B_i\), \(s_{i,r,t}\) denotes the robot joint state, and \(g_{i,r,t}\) denotes the gripper state.
Hi-SCoPE maps each raw pose to a canonical camera-frame pose through a global alignment transform and a per-frame correction:
{\setlength{\abovedisplayskip}{3pt}
\setlength{\belowdisplayskip}{3pt}
\begin{equation}
    \tilde T^{cam}_{i,r,t}
    =
    E_{i,r,t}\,
    \Delta T_{i,r}\,
    T^{B_i}_{i,r,t}.
    \label{eq:hiscope_pose}
\end{equation}}%
Here, \(\Delta T_{i,r}\in SE(3)\) is the global alignment transform shared within video \(r\), establishing a common camera-frame reference for the trajectory.
The residual \(E_{i,r,t}\in SE(3)\) corrects the remaining per-frame mismatch in this reference.
The camera frame is the left endoscopic optical frame, used for visual alignment, while stereo images serve as policy observations.
For bimanual tasks, Hi-SCoPE is applied independently to each arm, and we omit the arm index for clarity.

\subsection{Differentiable Visual Alignment}

To align action targets with the policy's visual observations, we compare the projected instrument geometry at a candidate pose with the observed instrument mask.
Differentiable silhouette rendering supplies the visual error used at both levels of the hierarchy.
We use a fixed articulated 3DGS model~\cite{kerbl3Dgaussians,Yang2026InstrSplate}, built once per instrument type from CAD geometry with Gaussian primitives rigidly attached to instrument links.
Given a candidate camera-frame pose \(\tilde T^{cam}_{i,r,t}\), the current joint state \(\bar s_{i,r,t}=s_{i,r,t}+\delta s_{i,r,t}\), gripper state \(g_{i,r,t}\), and camera intrinsics \(K^{cam}\), the renderer produces a soft instrument silhouette:
\begin{equation}
    \tilde M_{i,r,t}
    =
    \mathcal R\!\left(
    \operatorname{FK}
    (G,\tilde T^{cam}_{i,r,t},\bar s_{i,r,t},g_{i,r,t}),
    K^{cam}\right).
    \label{eq:render_model}
\end{equation}
Here, \(\operatorname{FK}\) applies the articulated joint transformations from \(\bar s_{i,r,t}\) and \(g_{i,r,t}\) to the fixed link geometry \(G\) before transforming it by the rigid reference pose \(\tilde T^{cam}_{i,r,t}\).
The rendered mask \(\tilde M_{i,r,t}\) is compared with the observed instrument mask \(M_{i,r,t}\) to define the visual alignment loss:
{\setlength{\abovedisplayskip}{3pt}
\setlength{\belowdisplayskip}{3pt}
\begin{equation}
    \mathcal L_{\text{vis}}(i,r,t)
    =
    \lambda_m
    \mathcal L_{\text{mask}}
    (\tilde M_{i,r,t},M_{i,r,t}).
    \label{eq:visual_loss}
\end{equation}}%
We instantiate \(\mathcal L_{\text{mask}}\) as a pixel-wise \(L_1\) loss between the rendered soft silhouette and the observed mask.
The observed masks are obtained by initializing SAM~2~\cite{ravi2024sam2} on the first frame with positive and negative point prompts generated by GPT-5.5~\cite{openai2026gpt55} and propagating the masks through the sequence.
Notably, our framework also supports differentiable mesh rendering.
We compare mesh rendering with 3DGS in Sec.~\ref{sec:ablation_hierarchy}.

\subsection{Hierarchical Surgical Action Canonicalization}
\label{sec:hiscope}

Aligning a recorded trajectory with a single global transform can correct the dominant offset between the PSM base and camera frames, but cannot capture pose discrepancies that vary from frame to frame.
Aligning the instrument pose independently to the observed mask in each frame allows local corrections, but mask noise, occlusion, and silhouette ambiguity can make neighboring pose estimates inconsistent.
Hi-SCoPE therefore first establishes a global alignment, then holds it fixed while refining local discrepancies under geometric and motion constraints.

\textbf{Stage~1: Global Alignment.}
Stage~1 uses visual evidence across the recorded trajectory to establish a common camera-frame reference.
Applying one rigid transform to all poses adjusts their overall alignment while preserving their relative motion.
We optimize only \(\Delta T_{i,r}\), keeping the raw poses, joint states, gripper states, and instrument geometry fixed.
The camera-frame pose is
{\setlength{\abovedisplayskip}{3pt}
\setlength{\belowdisplayskip}{3pt}
\begin{equation}
    \tilde T^{cam}_{i,r,t}
    =
    \Delta T_{i,r}T^{B_i}_{i,r,t}.
    \label{eq:global_pose}
\end{equation}}%
Using the renderer in Eq.~\eqref{eq:render_model}, we minimize the mean visual alignment loss over the video:
{\setlength{\abovedisplayskip}{3pt}
\setlength{\belowdisplayskip}{3pt}
\begin{equation}
    \mathcal L_{\text{global}}^{(i,r)}
    =
    \frac{1}{L_{i,r}}
    \sum_{t=1}^{L_{i,r}}
    \mathcal L_{\text{vis}}(i,r,t).
    \label{eq:global_objective}
\end{equation}}%
Per-trajectory estimation allows \(\Delta T_{i,r}\) to absorb global offsets associated with trajectory-dependent kinematic discrepancies.
It therefore provides an effective trajectory-level alignment rather than a unique physical base-to-camera transform.

In both stages, we parameterize rigid transforms by a unit quaternion and a translation vector, normalizing the quaternion after each gradient update.
In Stage~1, however, large initial pose offsets can leave the rendered silhouette with little overlap with the observed mask, so the mask loss provides weak directional guidance for gradient-based alignment.
We therefore initialize the global transform through a coarse-to-fine search over translation and rotation, using instrument-mask IoU to select candidates and guide progressively finer searches.
Once sufficient overlap is obtained, the selected transform provides a starting point for gradient-based optimization to refine the visual alignment.

\textbf{Stage~2: Local Refinement.}
After global alignment, discrepancies that vary with instrument configuration and motion can remain along the trajectory.
Holding \(\Delta T_{i,r}\) fixed provides a common reference for introducing the local flexibility needed to correct these discrepancies.
We jointly optimize the per-frame pose correction \(E_{i,r,t}\) and joint correction \(\delta s_{i,r,t}\).
Following articulated instrument refinement in Instrument-Splatting~\cite{Yang2026InstrSplate}, \(\delta s_{i,r,t}\) refines the wrist pitch and both jaw-tip angles in the articulated rendering model (Eq.~\eqref{eq:render_model}).
The full canonical pose is given by Eq.~\eqref{eq:hiscope_pose}.

This local freedom requires constraints to discourage corrections driven by unreliable visual evidence.
The Stage~2 objective combines visual alignment with geometric and relative-motion priors:
{\setlength{\abovedisplayskip}{3pt}
\setlength{\belowdisplayskip}{3pt}
\begin{equation}
\begin{aligned}
    \mathcal L_{\text{frame}}^{(i,r)}
    ={}&
    \sum_{t=1}^{L_{i,r}}
    \mathcal L_{\text{vis}}(i,r,t)
    +
    \lambda_{\text{RCM}}
    \sum_{t=1}^{L_{i,r}}
    \mathcal L_{\text{RCM}}(i,r,t)
    \\
    &+
    \lambda_{\Delta}
    \sum_{t=1}^{L_{i,r}-1}
    \mathcal L_{\Delta\text{motion}}(i,r,t).
\end{aligned}
    \label{eq:frame_objective}
\end{equation}}%

Mask alignment supervises the projected silhouette, but does not explicitly enforce the instrument's three-dimensional motion geometry.
For an instrument operating about a remote center of motion (RCM), its shaft axes should remain consistent with a common pivot throughout the trajectory.
Following SurgCalib~\cite{wu2026surgcalibgaussiansplattingbasedhandeye}, the RCM loss \(\mathcal L_{\text{RCM}}(i,r,t)\) penalizes shaft deviations from this pivot, discouraging corrections that match the observed masks but imply geometrically inconsistent shaft motion.

Temporal structure provides an additional constraint because accurate mask alignment in individual frames does not prevent abrupt changes between their pose estimates.
To regularize these changes, we compute a fixed reference from neighboring raw poses,
\(
P^K_{i,r,t}=(T^{B_i}_{i,r,t})^{-1}T^{B_i}_{i,r,t+1},
\)
and compare it with the corresponding canonical relative motion,
\(
\tilde P^{cam}_{i,r,t}=(\tilde T^{cam}_{i,r,t})^{-1}\tilde T^{cam}_{i,r,t+1}.
\)
Without per-frame pose corrections (\(E_{i,r,t}=I\)), the global transform cancels from the neighboring-frame relative motion, giving \(\tilde P^{cam}_{i,r,t}=P^K_{i,r,t}\).
The recorded relative motion thus provides a structural reference that is unaffected by the common global alignment offset.
We use it as a soft prior to discourage unnecessary changes to the demonstrated motion while allowing corrections supported by the visual and RCM objectives.
The relative-motion loss is
{\setlength{\abovedisplayskip}{3pt}
\setlength{\belowdisplayskip}{3pt}
\begin{equation}
\begin{aligned}
    \mathcal L_{\Delta\text{motion}}(i,r,t)
    ={}&
    \left\|
    \operatorname{Log}
    \left(
    \operatorname{Rot}(P^K_{i,r,t})^{\top}
    \operatorname{Rot}(\tilde P^{cam}_{i,r,t})
    \right)^\vee
    \right\|_2^2
    \\
    &+
    \left\|
    \operatorname{Trans}(P^K_{i,r,t})
    -
    \operatorname{Trans}(\tilde P^{cam}_{i,r,t})
    \right\|_2^2.
\end{aligned}
    \label{eq:delta_motion_loss}
\end{equation}}%
Here, \(\operatorname{Rot}(\cdot)\) and \(\operatorname{Trans}(\cdot)\) extract rotation and translation, respectively.
The \(SO(3)\) logarithm followed by \((\cdot)^\vee\) gives the rotation-error vector.
Relative motion is used only for regularization, while the policy targets remain absolute camera-frame poses.
Together, these priors guide local refinement within the global reference while allowing the trajectory to follow the visual evidence.

\subsection{Canonical Demonstration Dataset and Policy Learning}
\label{sec:canonical_policy_learning}

The final action targets retain both the global alignment and the local refinements.
Expressed as absolute camera-frame poses, they allow source demonstrations to be aggregated under a common action representation.
The canonical demonstration dataset is
\(\tilde{\mathcal D}
=\{
(o_{i,r,t},\tilde a^{cam}_{i,r,t})
\,\big|\,
i=1,\ldots,N,\,
r=1,\ldots,R_i,\,
t\in\mathcal T_{i,r}
\},
\)
where \(\mathcal T_{i,r}=\{1,\ldots,L_{i,r}-H\}\) denotes the valid time indices for which the full \(H\)-step action chunk is available.
We define a per-step camera-frame target as
{\setlength{\abovedisplayskip}{3pt}
\setlength{\belowdisplayskip}{3pt}
\begin{equation}
\psi(\tilde T^{cam}_{i,r,t},g_{i,r,t})
=
[p^\top,\rho(R)^\top,g_{i,r,t}]^\top.
\label{eq:canonical_action_chunk}
\end{equation}}%
Here, \(\tilde T^{cam}_{i,r,t}=[R,p]\), \(p\in\mathbb R^3\) is the camera-frame translation, and \(\rho(R)\in\mathbb R^6\) is the rotation representation formed by the first two columns of \(R\)~\cite{Zhou_2019_CVPR}.
The target at time \(t\) is the future action chunk
\(
\tilde a^{cam}_{i,r,t}
=
[
\psi(\tilde T^{cam}_{i,r,t+1},g_{i,r,t+1}),
\ldots,
\psi(\tilde T^{cam}_{i,r,t+H},g_{i,r,t+H})
].
\)
For bimanual tasks, the per-arm action chunks are concatenated along the action dimension.
We train ACT~\cite{zhao2023act} on these canonical demonstration datasets in the shared camera-frame absolute action space using its standard action-chunk prediction objective.

\subsection{Deployment}
\label{sec:deployment_adapter}

A canonical action specifies a desired tool pose in the camera frame.
To realize it on the target robot, we combine global calibration with pose-dependent compensation.
For each arm in each target setup \(j\), we apply both stages of Hi-SCoPE to a predefined calibration trajectory.
Using the estimated global transform \(\Delta T_j\), an offline Gaussian process regression (GPR) model learns corrections from the refined camera-frame poses to the corresponding globally aligned recorded commands~\cite{Mahler2014GPR}.
Its product RBF kernel accounts for position and orientation.

At execution, the policy predicts an action chunk \(\hat a^{cam}_{j,t}=\pi_\theta(o_{j,t})\).
For each decoded pose \(T^\star=[R^\star,p^\star]\), GPR predicts position and left-multiplicative rotation-vector corrections:
{\setlength{\abovedisplayskip}{3pt}
\setlength{\belowdisplayskip}{3pt}
\begin{equation}
    (\widehat{\delta p},\widehat{\delta r})
    =
    f_j(T^\star).
    \label{eq:gpr_compensation}
\end{equation}}%
The executable PSM pose is
{\setlength{\abovedisplayskip}{3pt}
\setlength{\belowdisplayskip}{3pt}
\begin{equation}
    T_{\text{cmd}}^{B_j}
    =
    (\Delta T_j)^{-1}
    \begin{bmatrix}
    \operatorname{Exp}\!\left(\widehat{\delta r}^{\wedge}\right)R^\star
    & p^\star+\widehat{\delta p}\\
    0^\top & 1
    \end{bmatrix}.
    \label{eq:adapter_absolute_pose}
\end{equation}}%
The gripper command is retained directly.
The Stage~2 joint corrections \(\delta s\) are omitted here, as they affect execution only indirectly through the jointly refined 6D poses used for policy training and GPR fitting.
With calibration and compensation fitting completed offline, execution requires only GPR evaluation and transform composition, while the task policy remains fixed.

\section{Experiments}
\label{sec:experiments}

\begin{figure}[t]
\vspace{5pt}
\centering
\includegraphics[width=0.45\textwidth]{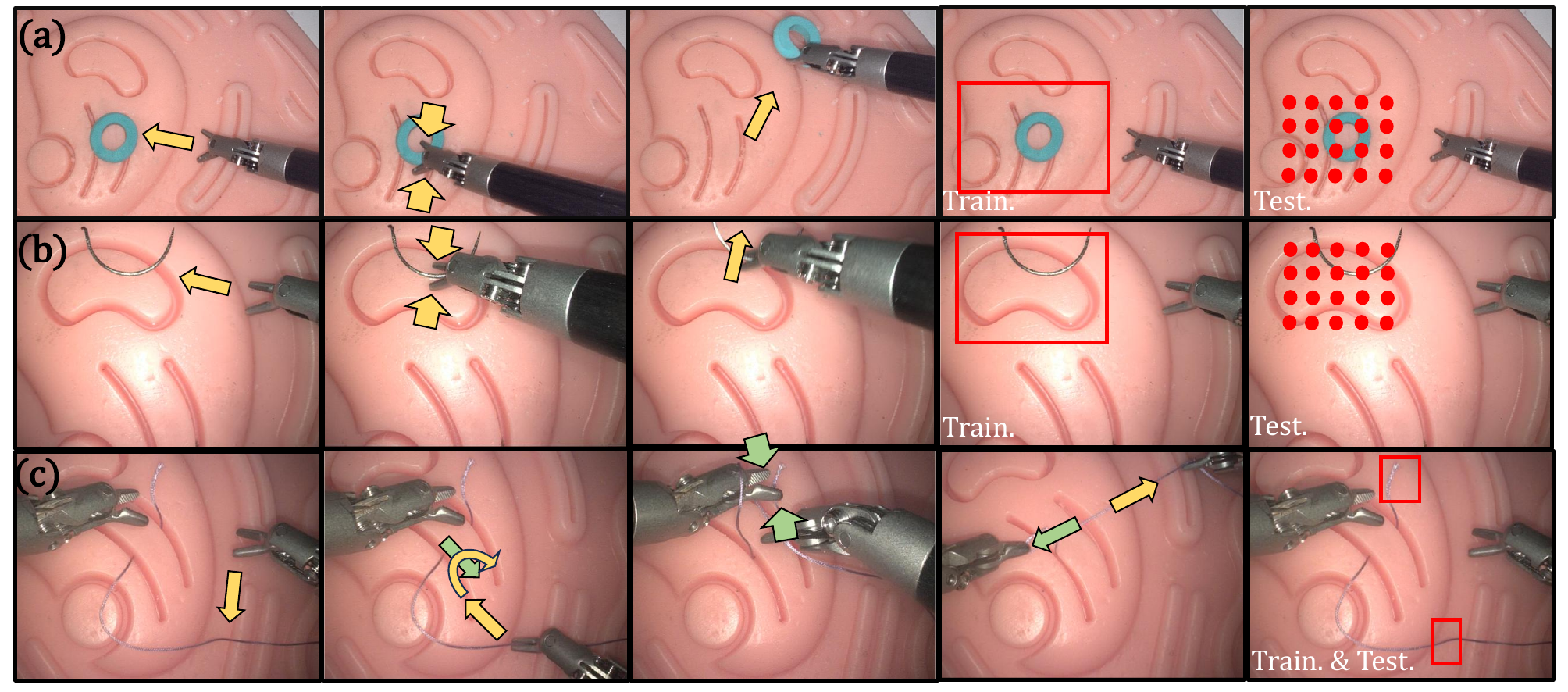}
\vspace{-0.5em}
\caption{\textbf{Policy evaluation tasks.} Example rollouts of (a) peg transfer, (b) needle pickup, and (c) knot tying. Right panels show the training and test regions. Red test markers schematically illustrate the distribution of test positions.}
\label{fig:policy_task}
\vspace{-2em}
\end{figure}

We evaluate Hi-SCoPE by examining whether action canonicalization improves both trajectory alignment and policy performance. 
Specifically, our evaluation addresses four core questions:
(i) Does Hi-SCoPE yield superior camera-frame trajectory alignment compared to alternative baselines?
(ii) Do canonical absolute camera-frame action labels improve policy performance in the endoscope-only setting?
(iii) How do the individual components of Hi-SCoPE contribute to trajectory alignment and policy performance?
(iv) How robust is Hi-SCoPE to perturbations in the input observations and initializations?

\subsection{Experimental Setup}
\label{sec:exp_setup}

\begin{table}[t]
\centering
\vspace{5pt}
\setlength{\abovecaptionskip}{0.3em}
\caption{\textbf{Setup Configurations.} PSM base poses expressed in the camera frame.}
\label{tab:setup_config}
\begingroup
\footnotesize
\setlength{\tabcolsep}{3pt}
\renewcommand{\arraystretch}{1.30}
\newcommand{\setuppose}[6]{\begingroup\renewcommand{\arraystretch}{1.0}\begin{tabular}[c]{@{}c@{}}\ensuremath{(#1,#2,#3)/}\\\ensuremath{(#4,#5,#6)}\end{tabular}\endgroup}
\begin{tabularx}{\linewidth}{@{}l *{2}{>{\centering\arraybackslash}X}@{}}
\toprule
Setup
& \shortstack{PSM 1 base in camera\\Trans. (m) / RPY ($^\circ$)}
& \shortstack{PSM 2 base in camera\\Trans. (m) / RPY ($^\circ$)} \\
\midrule
Source 1 & \setuppose{0.54}{-0.41}{0.50}{-128}{-22}{-153} & \setuppose{0.66}{0.35}{0.46}{-50}{-29}{149} \\
\addlinespace[2pt]
Source 2 & \setuppose{0.56}{-0.51}{0.41}{-142}{-14}{-144} & \setuppose{0.68}{0.45}{0.35}{-33}{-15}{136} \\
\addlinespace[2pt]
Test 1 ($T_1$) & \setuppose{0.54}{-0.35}{0.52}{-121}{-25}{-158} & \setuppose{0.65}{0.28}{0.49}{-61}{-33}{157} \\
\addlinespace[2pt]
Test 2 ($T_2$) & \setuppose{0.55}{-0.46}{0.45}{-135}{-18}{-148} & \setuppose{0.67}{0.41}{0.40}{-40}{-22}{141} \\
\addlinespace[2pt]
Test 3 ($T_3$) & \setuppose{0.56}{-0.54}{0.34}{-150}{-8}{-140} & \setuppose{0.70}{0.49}{0.29}{-26}{-10}{133} \\
\bottomrule
\end{tabularx}
\endgroup
\vspace{-2em}
\end{table}

\textbf{Data Collection and Setup Configurations.} 
We collect synchronized endoscopic video and robot kinematic data at 24\,Hz on the platform in Fig.~\ref{fig:first}, without temporal downsampling for optimization or policy training. 
Each frame contains stereo RGB observations, the PSM end-effector pose, joint state, and gripper state. 
We use five robot-camera setups, including two source setups for demonstration collection and three target setups ($T_1$, $T_2$, and $T_3$) for policy evaluation, as summarized in Table~\ref{tab:setup_config}.
The endoscopic camera remains fixed across all setups, while the PSM base poses vary, allowing us to evaluate setup changes with a fixed camera viewpoint.
For each task, we collect 100 expert demonstrations per source setup for policy training.
No target-setup demonstrations are used for policy training.

\textbf{Surgical Manipulation Tasks.} 
We evaluate three surgical manipulation tasks adapted from the Open-H-Embodiment dataset~\cite{consortium2026openhembodimentlargescaledatasetenabling}: peg transfer, needle pickup, and knot tying, as shown in Fig.~\ref{fig:policy_task}. 
\textit{Peg transfer} and \textit{needle pickup} assess single-arm precision manipulation, where small errors in action labels can affect reaching and grasping accuracy. 
A rollout is considered successful if the policy grasps and transfers the peg to a predefined region, or lifts the needle above a threshold height.
For these two tasks, peg or needle positions are randomized within the red boxes in Fig.~\ref{fig:policy_task} during training, while testing uses 25 fixed positions.
\textit{Knot tying} evaluates bimanual coordination and long-horizon contact-rich manipulation. 
The right arm grasps the long thread, loops it around the left arm, and pulls both threads apart to form a knot.
Thread positions are randomized within the designated red regions during both training and testing. A rollout is successful only when a valid knot is completed.

\textbf{Baselines.} 
\textit{Raw poses} uses recorded PSM poses directly.
\textit{H-R actions} uses SRT's hybrid-relative representation~\cite{kim2024surgicalrobottransformersrt}.
\textit{Instrument-Splatting}~\cite{Yang2026InstrSplate} refines poses and joint angles for every frame of the demonstration with 3DGS.
\textit{SurgCalib}~\cite{wu2026surgcalibgaussiansplattingbasedhandeye} uses multi-stage RCM-constrained alignment to estimate a hand-eye transform per demonstration and correct its poses.
We retain the original optimization hyperparameters.
Instrument-Splatting uses 800 iterations per frame.
SurgCalib uses 600 Stage~1 iterations and 200 Stage~2 iterations per frame.
Notably, both baselines are adapted reproductions: Instrument-Splatting uses grid-search initialization instead of PnP, and SurgCalib omits keypoint-alignment loss because robust instrument keypoint detection was unavailable in our setting.

\begin{figure}[t]
\vspace{5pt}
\centering
\includegraphics[width=0.45\textwidth]{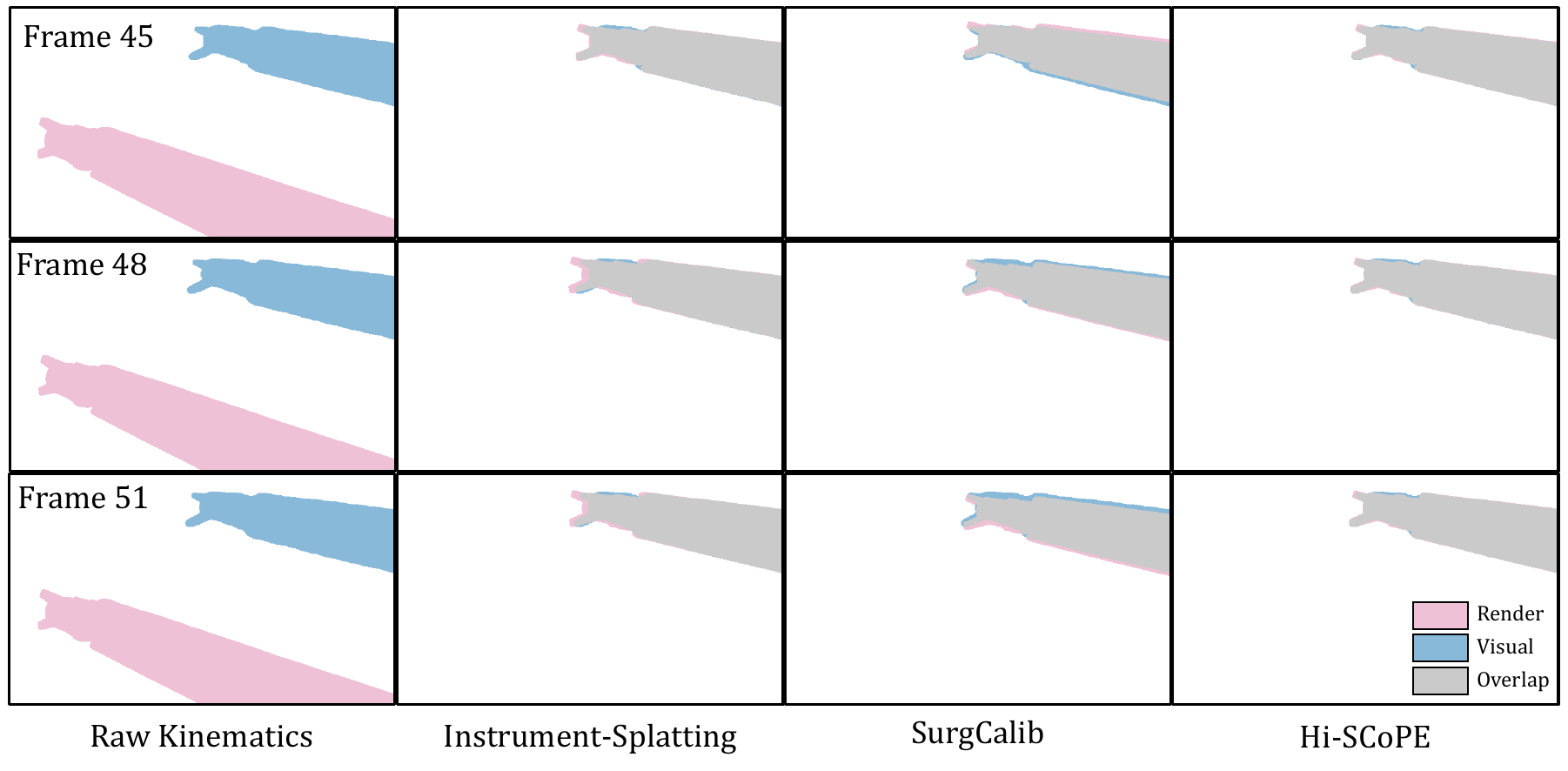}
\vspace{-0.3em}
\caption{\textbf{Visual comparison of trajectory alignment methods.} Three temporally adjacent frames of a needle pickup demonstration are selected to contrast Hi-SCoPE against raw poses and two different alignment methods.}
\label{fig:alignment_visual}
\vspace{-2em}
\end{figure}

\textbf{Metrics.}
\textit{Trajectory alignment.}
All alignment evaluations use the same five needle-pickup sequences (340 frames).
We compute PSNR (dB) and SSIM over the full image using rendered and SAM~2 reference masks binarized at 0.5, then average each metric equally over all frames to obtain mPSNR and mSSIM.
MRE (px) averages Euclidean pixel distances between projected landmarks and shared manual 2D annotations over all valid points across all frames.
\textit{Policy performance.}
For each method, task, and target configuration, we evaluate 25 rollouts.
Task success rate (SR, \%) is the number of successful rollouts divided by 25, expressed as a percentage.

\textbf{Parameter Settings.}
Optimization and ACT training use an NVIDIA RTX~4090.
\textit{Hi-SCoPE.}
Each video is optimized with a fixed Gaussian model.
We use Adam for 200 Stage~1 and 600 Stage~2 sweeps. 
Each sweep processes all frames before one update.
The learning rates for quaternion rotation and translation are $(6\times10^{-3},2\times10^{-3})$ in Stage~1 and $(10^{-3},10^{-4})$ in Stage~2.
Stage~2 also optimizes wrist pitch and both jaw-tip angles at base rates $5\times10^{-3}$ and $10^{-2}$, respectively.
All Stage~2 rates share a cosine multiplier from 1 to 2.5 over sweeps 1 to 100 and from 2.5 to 0.03 over sweeps 101 to 600.
Stage~1 minimizes mean mask L1 over frames.
Stage~2 sums frame losses with mask L1, RCM, and relative-motion weights of $1$, $10^{-4}$, and $3\times10^{-4}$, respectively.
Global initialization starts from identity and uses a coarse-to-fine search for a single global correction.
We alternate translation and XYZ-rotation searches, initially using per-axis candidate offsets of $\{-10,0,10\}$ followed by $\{-5,0,5\}$, in millimeters for translation and degrees for rotation.
Candidate corrections are scored by mean instrument-mask IoU over up to three evenly spaced frames, and the scores guide further refinement.
Once the mean IoU exceeds $0.5$, the selected global correction initializes the subsequent optimization.
\textit{Policy training.} 
All policies use ACT~\cite{zhao2023act} and identical endoscopic observations.
For policy evaluation, we independently train one policy per method or variant and task, reusing its checkpoint across target setups.
We train each policy for 100k iterations with batch size 12, learning rate $10^{-5}$.
We otherwise follow the SRT architecture and training hyperparameters~\cite{kim2024surgicalrobottransformersrt}, with input resolution $1200\times675$.

\textbf{Deployment Calibration.}
For each arm and target setup, $D_1$, $D_2$, and $D_S$ use the same calibration data collected at 50 predefined poses.
$D_1$ maps camera-frame predictions to commands using the inverse Stage~1 global transform.
$D_2$ adds pose-dependent GPR compensation fitted offline from two-stage Hi-SCoPE calibration.
All methods under $D_2$ share the same fitted global transform and GPR model.
$D_S$ uses the global calibration estimated by SurgCalib.
For each method and task, calibration comparisons reuse the same policy checkpoint.
Raw and H-R actions use native execution.

\subsection{Camera-Frame Trajectory Alignment Evaluation}
\label{sec:calibration_eval}

\begin{table}[t]
    \centering
    \vspace{5pt}
    \setlength{\abovecaptionskip}{0.3em}
    \caption{\textbf{Camera-frame trajectory alignment.} Runtime covers initialization search and optimization over five needle-pickup sequences (340 frames), excluding segmentation and model preparation. Runtime is omitted for the stage ablations because their iteration counts differ.}
    \label{tab:calibration_error}
    \begingroup
    \footnotesize
    \setlength{\tabcolsep}{3pt}
    \begin{tabular*}{\linewidth}{@{\extracolsep{\fill}}lcccc@{}}
        \toprule
        Method & mPSNR $\uparrow$ & mSSIM $\uparrow$ & MRE (px) $\downarrow$ & \shortstack{Total Time\\(min) $\downarrow$} \\
        \midrule
        Raw Poses & 6.79 & 0.770 & 211.50 & - \\
        Instrument-Splatting& 24.40 & 0.987 & 14.01 & 88.48 \\
        SurgCalib& 17.28 & 0.962 & 24.23 & 89.46 \\
        Hi-SCoPE & \textbf{25.20} & \textbf{0.988}& \textbf{9.97} & 78.78 \\
        \midrule
        Hi-SCoPE w/o joint & 24.18 & 0.987 & 11.49 & 68.37 \\
        Hi-SCoPE (mesh) & 23.29 & 0.985 & 11.88 & \textbf{63.60}\\
        Hi-SCoPE w/o Stage 1 & 24.30 & 0.987 & 14.02 & - \\
        Hi-SCoPE w/o Stage 2 & 20.48 & 0.979 & 19.22 & - \\
        \bottomrule
    \end{tabular*}
    \endgroup
    \vspace{-2em}
\end{table}

\begin{table*}[t]
\centering
\vspace{5pt}
\setlength{\abovecaptionskip}{0.3em}
\caption{Imitation learning success rates (\%) across target configurations.}
\label{tab:il_success}
\begingroup
\footnotesize
\setlength{\tabcolsep}{2pt}
\renewcommand{\arraystretch}{1.30}
\resizebox{\textwidth}{!}{
\begin{tabular}{@{}l c
  *{4}{w{c}{2em}} p{2pt}
  *{4}{w{c}{2em}} p{2pt}
  *{4}{w{c}{2em}} p{2pt}
  c@{}}
\toprule
\multirow{2}{*}{Method} & \multirow{2}{*}{Calibration}
& \multicolumn{4}{c}{Peg Transfer} & & \multicolumn{4}{c}{Needle Pickup} & & \multicolumn{4}{c}{Knot Tying} & & \multirow{2}{*}{\shortstack{Overall\\Avg.}} \\
\cmidrule(lr){3-6}\cmidrule(lr){8-11}\cmidrule(lr){13-16}
& & $T_1$ & $T_2$ & $T_3$ & Avg.
& & $T_1$ & $T_2$ & $T_3$ & Avg.
& & $T_1$ & $T_2$ & $T_3$ & Avg. & & \\
\midrule
Raw & -- & 0 & 72 & \textbf{96} & 56.0 &  & 72 & 52 & 4 & 42.7 &  & 0 & 28 & 0 & 9.3 &  & 36.0 \\
H-R & -- & 72 & 36 & 12 & 40.0 &  & 76 & 52 & 16 & 48.0 &  & 44 & 28 & 24 & 32.0 &  & 40.0 \\
Instrument-Splatting & $D_2$ & 88 & \textbf{100} & 88 & 92.0 &  & \textbf{96} & 84 & 76 & 85.3 &  & 0 & 0 & 24 & 8.0 &  & 61.8 \\
SurgCalib & $D_2$ & 84 & 80 & 72 & 78.7 &  & 80 & 84 & \textbf{92} & 85.3 &  & 28 & 28 & 44 & 33.3 &  & 65.8 \\
SurgCalib & $D_S$ & \textbf{96} & 60 & 92 & 82.7 &  & 84 & 92 & 72 & 82.7 &  & 40 & 40 & 36 & 38.7 &  & 68.0 \\
\textbf{Hi-SCoPE} & $D_2$ & 92 & 96 & \textbf{96} & \textbf{94.7} &  & \textbf{96} & \textbf{100} & \textbf{92} & \textbf{96.0} &  & \textbf{52} & \textbf{56} & \textbf{72} & \textbf{60.0} &  & \textbf{83.6} \\
\bottomrule
\end{tabular}
}
\endgroup
\begin{minipage}{\textwidth}
\scriptsize
\vspace{5pt}
Avg. is the equally weighted configuration mean. Overall SR is the equally weighted mean of the three task averages. Bold marks the best value in each column.
\end{minipage}
\vspace{-2em}
\end{table*}

We evaluate the camera-frame trajectory alignment produced by Hi-SCoPE against raw kinematics, Instrument-Splatting, and SurgCalib on five needle-pickup demonstrations.
Compared with Instrument-Splatting, the strongest external baseline in MRE, Hi-SCoPE reduces MRE from 14.01 to 9.97 pixels and also achieves the highest mPSNR and mSSIM among the compared methods, as shown in Table~\ref{tab:calibration_error}.
Fig.~\ref{fig:alignment_visual} further illustrates this improvement, with Hi-SCoPE maintaining close alignment between the rendered and observed instruments across the three displayed frames.
These comparisons show that Hi-SCoPE improves the image-space alignment of camera-frame trajectories, increasing their consistency with the visual observations.

\subsection{Imitation Learning Evaluation}
\label{sec:il_eval}

We evaluate whether Hi-SCoPE's canonical action labels improve imitation learning by training ACT policies on the two source setups and testing them on the three held-out target setups.
Instrument-Splatting, SurgCalib, and Hi-SCoPE are evaluated under $D_2$, with SurgCalib also evaluated under $D_S$.
As shown in Table~\ref{tab:il_success}, Hi-SCoPE achieves 83.6\% overall task success, compared with 68.0\% for the strongest baseline configuration, SurgCalib under $D_S$.
Under the common $D_2$ deployment setting, its advantage over SurgCalib is 17.8 percentage points.
Hi-SCoPE also outperforms the strongest baseline for each task in target-averaged success, with the largest margin on knot tying.
These comparisons support the value of Hi-SCoPE's camera-frame action supervision for endoscope-only policies across the tested PSM configurations, with benefits extending from single-arm manipulation to bimanual knot tying.

\subsection{Ablation Studies}
\label{sec:ablation_hierarchy}

\begin{table}[t]
\centering
\caption{\textbf{Ablation of Hi-SCoPE.} Success rates (\%) over 25 rollouts per task on $T_2$. Avg. weights tasks equally. The full-model row reuses the $T_2$ results in Table~\ref{tab:il_success}.}
\label{tab:hiscope_policy_ablation}
\begingroup
\footnotesize
\setlength{\tabcolsep}{3pt}
\renewcommand{\arraystretch}{1.25}
\resizebox{\linewidth}{!}{
\begin{tabular}{@{}l c c c c c@{}}
\toprule
Method & Calibration & Peg & Needle & Knot & Avg. \\
\midrule
\textbf{Hi-SCoPE (full)} & $D_2$ & \textbf{96} & \textbf{100} & \textbf{56} & \textbf{84.0} \\
\midrule
Hi-SCoPE w/o Stage 1 & $D_2$ & 88 & 64 & 32 & 61.3 \\
Hi-SCoPE w/o Stage 2 & $D_2$ & \textbf{96} & 52 & 32 & 60.0 \\
Hi-SCoPE w/o joint & $D_2$ & 88 & 96 & 40 & 74.7 \\
Hi-SCoPE (PSM base) & $D_2$ & 80 & 36 & 20 & 45.3 \\
Hi-SCoPE & $D_1$ & \textbf{96} & 92 & 28 & 72.0 \\
\bottomrule
\end{tabular}
}
\endgroup
\vspace{-2em}
\end{table}

We examine the contributions of individual components by comparing full Hi-SCoPE with the following variants.

\textbf{Canonicalization stages.}
We remove Stage~1 or Stage~2 from label construction to assess their contributions.
Without Stage~1, we initialize each frame separately, fix $\Delta T_{i,r}=I$, and retain the local optimization budget.
Removing Stage~1 or Stage~2 increases MRE from 9.97 to 14.02 or 19.22 pixels, respectively, in Table~\ref{tab:calibration_error}.
Average task success on $T_2$ also decreases from 84.0\% to 61.3\% without Stage~1 and to 60.0\% without Stage~2 in Table~\ref{tab:hiscope_policy_ablation}.
Stage~2 improves needle-pickup and knot-tying success, while peg-transfer success is unchanged.
These results support combining global alignment and local refinement to improve trajectory alignment and policy supervision.

\textbf{Joint refinement.}
To evaluate joint optimization in Stage~2, Hi-SCoPE w/o joint keeps wrist pitch and both jaw-tip angles fixed while refining pose corrections.
Enabling joint optimization reduces MRE from 11.49 to 9.97 pixels in Table~\ref{tab:calibration_error} and raises average policy success from 74.7\% to 84.0\%, with the largest task gain on knot tying in Table~\ref{tab:hiscope_policy_ablation}.
These results support joint refinement for visual alignment and effective action supervision.

\begin{table}[t]
\centering
\setlength{\abovecaptionskip}{0.3em}
\caption{\textbf{Effect of relative-motion regularization on high-order trajectory variation.}
Translational and rotational accelerations are measured in $\mathrm{m/s}^2$ and $^\circ\mathrm{/s}^2$.
Translational and rotational jerks are measured in $\mathrm{m/s}^3$ and $^\circ\mathrm{/s}^3$.}
\label{tab:relative_motion_ablation}
\begingroup
\footnotesize
\setlength{\tabcolsep}{2.5pt}
\renewcommand{\arraystretch}{1.15}
\resizebox{\linewidth}{!}{
\begin{tabular}{@{}l|cc|cc|cc@{}}
\toprule
& \multicolumn{2}{c|}{Acc. P95} & \multicolumn{2}{c|}{Jerk P95} & \multicolumn{2}{c}{Traj. Align.} \\
Trajectory & Trans. & Rot. & Trans. & Rot. & mPSNR & mSSIM \\
\midrule
Raw trajectories & 0.20 & 158.13 & 5.73 & 4841.20 & - & - \\
\midrule
$\lambda_\Delta=0$ & 0.82 & 1649.29 & 32.21 & 79121.55 & 25.22 & 0.988 \\
$\lambda_\Delta=3\times10^{-4}$ & 0.48 & 165.46 & 17.88 & 5244.62 & 25.20 & 0.988 \\
\bottomrule
\end{tabular}
}
\endgroup
\vspace{-2em}
\end{table}

\textbf{Relative-motion regularization.}
\label{sec:relative_motion_ablation}
To assess whether the relative-motion term smooths trajectories in Stage~2 refinement, we compare acceleration and jerk of translational and rotational motions with and without this term, keeping all other settings fixed.
Raw kinematics provides a motion-scale reference.
Adding the term reduces P95 translational and rotational jerk by 44.5\% and 93.4\%, respectively, and also lowers both acceleration metrics, as shown in Table~\ref{tab:relative_motion_ablation}.
Meanwhile, mPSNR decreases by only 0.02~dB and mSSIM remains unchanged at the reported precision.
The relative-motion term thus limits high-order variation in Hi-SCoPE's refined trajectories with little change in visual alignment.

\textbf{Rendering representation.}
To assess the role of 3DGS, we replace it with differentiable mesh rendering derived from the same CAD model, keeping the data, losses, initialization, optimizer, and optimization budget unchanged.
With mesh rendering, MRE increases from 9.97 to 11.88 pixels, while runtime decreases from 78.78 to 63.60 minutes, as reported in Table~\ref{tab:calibration_error}.
Thus, 3DGS improves alignment accuracy at the cost of longer offline processing.

\textbf{Action representation.}
To isolate the effect of the action coordinate frame, we re-express the same Hi-SCoPE-corrected trajectories in the PSM base frame instead of the camera frame.
At deployment, predicted base-frame poses are left-multiplied by the target-setup $\Delta T_j$, then processed by the shared $D_2$ GPR compensation and inverse global mapping.
As shown in Table~\ref{tab:hiscope_policy_ablation}, average policy success decreases from 84.0\% to 45.3\%.
This supports camera-frame actions for learning across PSM configurations from endoscopic observations.

\textbf{Deployment calibration.}
To evaluate deployment compensation, we compare the same Hi-SCoPE policies under $D_1$ and $D_2$.
As shown in Table~\ref{tab:hiscope_policy_ablation}, the latter increases average task success by 12.0 percentage points, with the largest improvement on knot tying at 28 percentage points, while peg-transfer success remains unchanged.
These results support the benefit of $D_2$ for the tested tasks.

\subsection{Robustness to Visual Occlusion and Initialization}
\label{sec:robustness}

\begin{table}[t]
\centering
\vspace{5pt}
\setlength{\abovecaptionskip}{0.3em}
\caption{\textbf{Robustness to visual occlusion and initialization.}}
\label{tab:robustness}
\begingroup
\footnotesize
\setlength{\tabcolsep}{2.2pt}
\renewcommand{\arraystretch}{0.95}
\resizebox{\linewidth}{!}{
\begin{tabular}{@{}lccccc@{\hspace{5pt}}cccc@{}}
\toprule
& \multicolumn{5}{c}{Visual Occlusion (\%)}
& \multicolumn{4}{c}{Approx. initial IoU} \\
\cmidrule(lr){2-6}\cmidrule(lr){7-10}
Metric
& 0 & 10 & 20 & 40 & 80
& 0.01 & 0.10 & 0.30 & 0.60 \\
\midrule
mPSNR $\uparrow$ & 25.20 & 22.62 & 20.46 & 14.87 & 9.26 & 18.86 & 25.18 & 25.20 & 25.21 \\
mSSIM $\uparrow$ & 0.988 & 0.984 & 0.979 & 0.953 & 0.871 & 0.944 & 0.988 & 0.988 & 0.988 \\
MRE $\downarrow$ & 9.97 & 23.69 & 40.20 & 110.20 & N/A & 855.82 & 9.79 & 9.81 & 9.81 \\
\bottomrule
\end{tabular}
}
\endgroup
\vspace{-2em}
\end{table}

\textbf{To examine sensitivity to reduced visual evidence}, we evaluate Hi-SCoPE on the same five needle-pickup sequences under synthetic mask occlusion.
In Table~\ref{tab:robustness}, MRE increases from 9.97 pixels without occlusion to 23.69 pixels at 10\% occlusion and 110.20 pixels at 40\% occlusion.
At 80\% occlusion, pose estimation fails, so MRE is reported as N/A.
The progressive degradation shows that substantial loss of visible instrument geometry remains a limitation of Hi-SCoPE's visual alignment.
\textbf{To assess initialization sensitivity}, we remove the default IoU requirement and select initializations near the mask IoUs listed in Table~\ref{tab:robustness}.
Initial IoUs near 0.10, 0.30, and 0.60 yield similar MRE values of 9.79--9.81 pixels, whereas the 0.01 condition yields 855.82 pixels.
These results show that Hi-SCoPE remains sensitive to severe initial mismatch, while producing similar alignment accuracy across the other tested initializations.

\section{CONCLUSION AND LIMITATIONS}
\label{sec:conclusion}

This paper presents Hi-SCoPE, a hierarchical action canonicalization framework for endoscope-only imitation learning across setups.
Global trajectory alignment and local pose refinement produce absolute camera-frame labels for policy supervision, while offline target-setup calibration and learned compensation support conversion of the fixed policy's predictions into executable commands.
Across three real-robot tasks and three held-out target setups with a fixed endoscopic viewpoint and varying manipulator base poses, Hi-SCoPE improves trajectory alignment and achieves 83.6\% overall success, exceeding the strongest baseline configuration by 15.6 percentage points.
The framework requires offline processing and target-setup calibration, remains sensitive to severe occlusion and poor initialization, and has not been validated against independent 3D ground truth, where silhouette supervision can couple rigid-pose and joint corrections.
Moreover, our evaluation is limited to varying PSM configurations on one platform under a fixed endoscopic viewpoint and a single training seed per policy.
Future work will explore online adaptation, broader multi-view and multi-seed evaluation, and more robust alignment.

\bibliographystyle{IEEEtran}
\bibliography{cite}

\end{document}